\documentclass[letterpaper, 10 pt, conference]{ieeeconf}  

\IEEEoverridecommandlockouts                              

\usepackage{graphics} 
\usepackage{amsmath,amssymb,bm,graphicx}
\usepackage{multirow}
\usepackage{subcaption}
\usepackage{xcolor}

\begin{document}

\title{\LARGE \bf
Launch Adapter Ring Detection and Pose Estimation for Robotic Grasping of In-Orbit Targets
}

\author{
Kirimamuni Supuni Kaveendya$^{1}$,
Lina Maria Amaya-Mejia$^{1}$,
Mohatashem Reyaz Makhdoomi$^{1}$,
Carol Martinez$^{1}$%
\thanks{$^{1}$Space Robotics (SpaceR) Research Group,
Interdisciplinary Centre for Security, Reliability and Trust (SnT),
University of Luxembourg, Luxembourg.
{\tt\small\{supuni.kirimamuni,
\tt\small carol.martinezluna\}@uni.lu}}
}

\maketitle
\thispagestyle{empty}
\pagestyle{empty}

\begin{abstract}
The Launch Adapter Ring (LAR) is a structural interface present on most satellites. Its rigidity and standardized geometry make it an attractive capture feature for on-orbit servicing (OOS) and active debris removal (ADR). This work presents a monocular vision pipeline for autonomous LAR detection and 6-DoF pose estimation to enable spacecraft grasping and capture. The proposed approach combines a lightweight YOLO26n detector for coarse localization with a geometry-based refinement stage that extracts ring boundaries through edge analysis and ellipse fitting. Using the known LAR dimensions, the recovered ring geometry is used to estimate the target pose. To resolve monocular circular pose ambiguities, we incorporate spacecraft-structure priors via vanishing-point analysis to disambiguate the ring’s orientation. The pipeline is validated on data collected at ZeroG Laboratory
facility at the University of Luxembourg. Results demonstrate accurate LAR detection and robust pose estimation under nominal conditions, while revealing sensitivity to severe specular reflections and image saturation.
\end{abstract}

\section{Introduction}

The accumulation of space debris is now one of the most pressing concerns in the field, threatening both the safe insertion of new spacecrafts and the continued operation of active satellites. This has brought Active Debris Removal (ADR) and On-Orbit Servicing (OOS) to the forefront of space mission research. OOS, which includes refueling and repairing, extends the operational lifespan of existing satellites, while ADR targets the removal of defunct objects and the long-term sustainability of the orbital environment. These missions require high levels of precision and adaptability, especially when operating in complex and dynamic orbital environments. 

\begin{figure}
    \centering
    \includegraphics[width=\columnwidth]{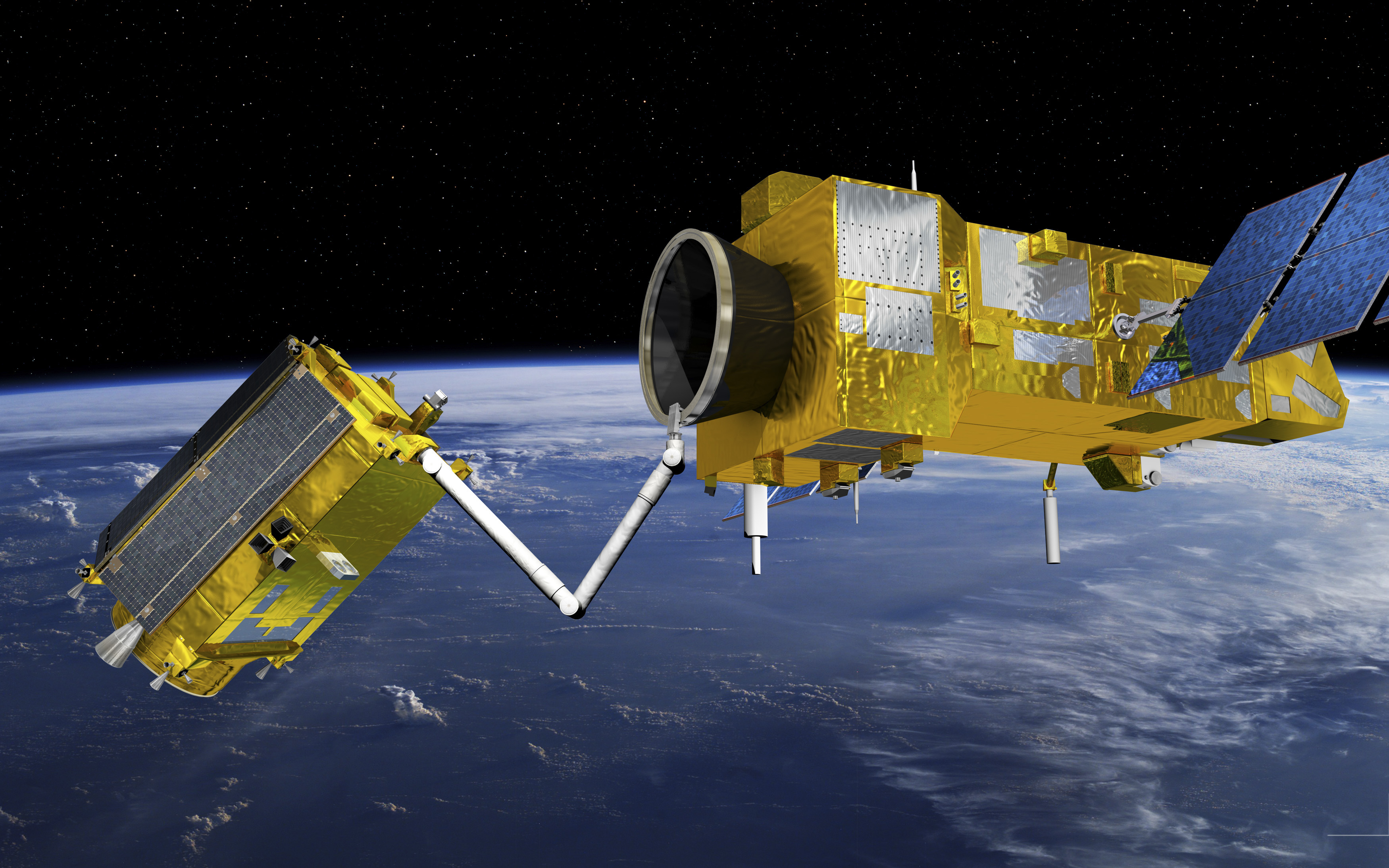}
    \caption{Simulated scenario of a servicer grasping a target satellite \cite{HATTY2022263}}
    \label{fig:placeholder}
\end{figure}

In order to improve autonomous OOS and ADR operations, the perception onboard the servicer satellite must reliably detect the target, estimate its relative pose, and identify suitable grasping features~\cite{Amaya_Mej_a_2024}. Among common features on a generic satellite, the Launch Adapter Ring (LAR) is a prominent capture interface. The LAR is a circular metallic flange that mechanically connects the satellite to the launch vehicle, and it is present on many satellites. As a rigid, load-bearing structure with distinct edges~\cite{henshaw2022grappling,10520942,10682976}, its circular boundary as shown in Fig. \ref{fig:placeholder} appears as an ellipse under perspective. This makes the LAR a well-suited geometric primitive for single-view, model-based pose estimation. Exploiting the LAR for robotic capture therefore requires reliable vision-based detection and pose estimation relative to the servicer’s camera. However, microgravity and harsh illumination complicate perception of such structures in space. Intense lighting and veiling reflections from insulation layers such as gold foils, can degrade the image contrast and features used for detection. Traditional fiducial-marker-based pose estimation and object-detection approaches can be accurate, but they typically require physical markers on the target and may be impractical for many missions. For this reason, vision-based detection of geometric features offers a promising approach for satellite detection and relative pose estimation.
This paper presents an end-to-end pipeline that takes a single image of a satellite and outputs a 6-DoF grasp-point pose on the LAR. A coarse detector localizes the ring; a fine stage refines its elliptical boundary; a closed-form conic-based solver recovers the ring’s pose. A disambiguation step resolves the inherent two-solution ambiguity that arises from fitting a single circular shape under perspective. Finally, a grasp-generation stage converts the ring pose into a gripper pose while accounting for the ring’s flanged geometry. We validate each stage against motion-capture ground truth on a dual-arm robotic testbed.
The main contributions of this work are summarized as follows:

\begin{itemize}
\item A hybrid perception framework that integrates deep learning and classical geometric-based for LAR detection.

\item A monocular LAR pose estimation method that exploits the known ring geometry and resolves the inherent mirror ambiguity through vanishing-point-based geometric disambiguation.

\item A grasp generation strategy that converts the recovered LAR pose into a physically feasible grasp pose on the ring for parallel-jaw robotic manipulation.

\item Experimental validation of the proposed perception pipeline under varying illumination conditions, demonstrating accurate ring detection, reliable pose estimation, and grasp generation on a robotic testbed.

\end{itemize}

\section{State of the Art}
In the field of vision-based pose estimation for space applications, some studies have investigated LAR detection and pose estimation~\cite{dAmico2021pose} \cite{s19235243}\cite{info13020095}\cite{2021-0363}\cite{7784029}. However, compared with more extensively studied visual targets on spacecraft such as docking interfaces and fiducial markers, LAR-based vision methods remain comparatively less explored. Several of these works~\cite{dAmico2021pose} \cite{s19235243} \cite{info13020095} \cite{2021-0363}\cite{7784029} use the Canny edge detector to extract the edges of the circular LAR,  then apply contour or line-based approaches to detect the ring by exploiting geometric cues such as convexity, gradient direction, and polygonal approximation. Following similar procedures, Xu et al.\cite{6485288}  detect edges and use randomized Hough transform (RHT) to fit ellipses. 

Velasquez et al.\cite{doi:10.2514/6.2013-4758} experimentally evaluate a vision-based system for pose estimation using the blue channel from an RGB (red-green-blue) image, which provides improved contrast between the ring and the insulation layer. They use the Canny detector to extract edges from the image. For feature extraction, they employ a modified version of FastEllipseExtraction (FEE) to locate candidate arcs and ellipses. FitEllipse is then used to compute the ellipse that best matches the known size and position of the LAR, and the ring is selected as the candidate ellipse with the lowest cost score.
Liu et al.\cite{LIU2020103532} propose a vision-based approach to detect the LAR and estimate its pose. The method first applies the Sobel operator for edge detection, followed by a length-based line segment detector that extracts piecewise-linear segments while preserving essential geometric structure (e.g., ellipses) and reducing data volume. It then uses a robust ellipse detection algorithm that can handle partial ellipses via edge-fragment searching and contour re-finding, demonstrating resilience to outliers, noise, and occlusions.

Zhan et al.\cite{info13020095} propose a neural-network-based method for LAR detection and pose estimation that addresses symmetry ambiguity. Their key idea is to break the circular symmetry by sampling the circle into uneven 3D points. However, this approach relies on prior-attached markers to disambiguate the pose. The LAR is detected using a semantic mask generated by a ResNet-based backbone, and the ring region is localized using a bounding box derived from the mask.

Overall, the existing literature indicates that Launch Adapter Rings (LARs) are among the most robust geometric primitives for robotic capture on spacecraft, and classical edge-based methods remain widely used because they can reliably extract the ring contours. Across both traditional and learning-based approaches, a common takeaway is that successful satellite pose estimation depends critically on accurate LAR detection. However, existing work has not sufficiently characterized how edge detection performance degrades under changing illumination, and how these effects propagate to pose estimation accuracy. Building on this gap, our work introduces an end-to-end hybrid modular pipeline for LAR detection and 6-DoF pose estimation under challenging imaging conditions. The method leverages the LAR’s concentric geometry to localize the ring and estimate the grasp-point pose, while explicitly analyzing how variations in illumination impact detection reliability and downstream pose estimation.

\section{On-orbit Robotic Grasping}

\subsection{System Overview}
\begin{figure}
    \centering
    \includegraphics[width=\columnwidth]{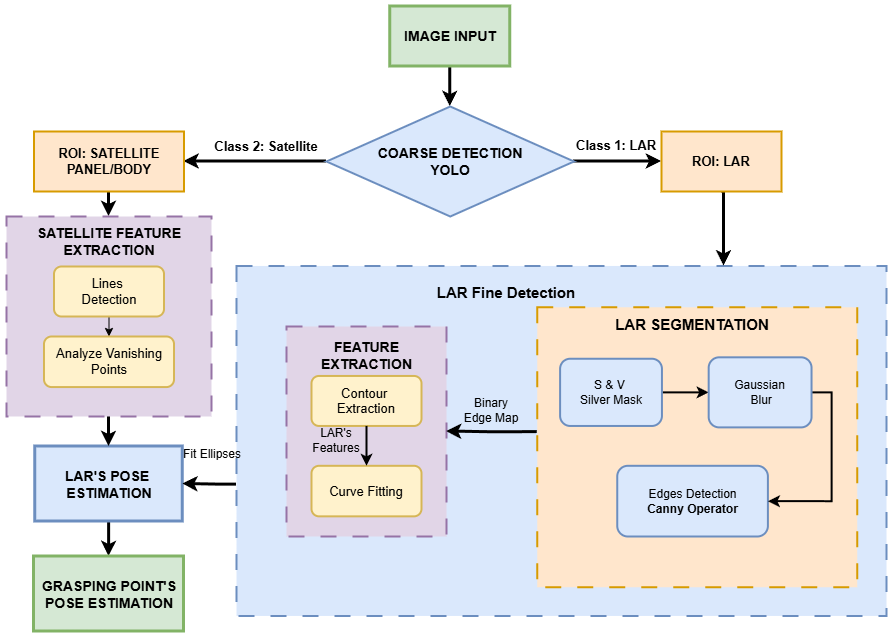}
    \caption{Overview of the proposed LAR detection, pose estimation, and grasp generation framework.}
    \label{fig:pipeline}
\end{figure}

The proposed system is a hybrid modular pipeline that transforms an RGB image of the target into a 6-DoF grasp pose ready for a robotic manipulator. The pipeline consists of four sequential stages: coarse detection, fine detection, LAR pose computation, and grasp-point pose computation. The detection and pose estimation are then validated against ground truth. Pipeline is shown in Fig. \ref{fig:pipeline}.
A coarse detector first localizes the LAR, returning a bounding box that crops the image around the ring and rejects surrounding clutter. We consider two variants for this stage: a classical geometry-driven detector and a learned YOLOv26n detector. We compare them because the choice involves a trade-off between robustness and compute, and the selected detector drives the remainder of the pipeline. The two approaches are described in Section III-B.

Within the cropped region, a fine detector fits the ring's elliptical boundary. A circle in 3D projects to an ellipse in the image, so the fitted ellipse provides the 2D signature from which the pose can be recovered. The ellipse is obtained via arc grouping under gradient-polarity consensus, which separates the outer and inner ring edges. Given the fitted ellipse, the ring’s known metric radius, and the camera intrinsics, pose recovery is performed using the Safaee-Rad conic solver~\cite{safaeerad1992}, which returns the 6-DoF pose of the supporting circle in closed form.

Finally, the estimated ring pose is converted into a grasp pose for the robotic manipulator. Using the known LAR geometry, we select a grasp point on the ring and orient the gripper to approach along the ring axis while closing across the ring between its inner and outer edges, as illustrated in Fig. \ref{fig:lar_geometry}.

\subsection{Coarse Detection of LAR}
To reduce computational time and improve robustness, we evaluate classical and data-driven approaches for coarse detection of the LAR and select the one with the best performance.
\subsubsection{Classical Approach}
The classical coarse detector localizes the LAR with a
geometry-driven, color-based segmentation that returns a region of interest.
The input RGB image is converted into HSV. 
A silver region mask is applied using a low-saturation, high-value band space thresholding 
to isolate metallic silver areas and to increase the robustness to gold-foil MLI reflections 
yellow metallic hues (H) are added to the mask.

\[
H_y \in [15^{\circ},40^{\circ}], \quad
S_y \in [30,120], \quad
V_y \in [80,255]
\]\vspace{-6pt}
A binary mask,
\[
M(p) = M_{\text{silver}}(p) \;\vee\; M_{\text{yellow}}(p)
\]
is obtained by combining the silver and yellow masks. The resulting mask is subjected to morphological opening and closing to remove small artifacts while preserving larger curved structures. The masked image is then smoothed using a 5\ X\ 5 Gaussian kernel to suppress noise. Using the detected metallic colors as priors, candidate contours are analyzed based on circularity and approximate size, enabling the estimation of a coarse bounding box around ring-like structures. This bounding box defines a high-confidence ROI. Once the ROI is identified, the algorithm isolates the LAR by focusing on the metallic structures within this cropped region.

\subsubsection{Data Driven Approach}
A learning-based detector is employed due to its robustness under realistic on-orbit imaging conditions, including high illumination, strong reflections, and partial occlusions \cite{spaice2026}. In this work, YOLO26n is selected as the coarse object detector due to its lightweight architecture and suitability for deployment on resource-constrained edge computing platforms. Such characteristics are particularly important for space applications, where computational resources are limited.\cite{jocher2026ultralyticsyolo26unifiedrealtime}.

The neural network (NN) processes the full image and predicts object bounding boxes together with the associated confidence scores. Two object classes are considered: \textit{LAR} and \textit{Satellite}. The \textit{LAR} class is used to localize the LAR and define the ROI for the subsequent fine ring-detection stage. The \textit{Satellite} class provides additional contextual information that can be exploited during pose interpretation and ambiguity resolution.

\subsection{Fine Detection of LAR}
\label{fine det classical}
\subsubsection{LAR feature extraction}
The coarse detector returns a bounding box around the region where the ring is expected to lie; within this ROI, ellipse detection is performed. Since the LAR is reflective, its image appearance differs from the surrounding background, producing a sharp change in brightness and intensity~\cite{s19235243}. Therefore, edge pixels are extracted to estimate the ring boundary by applying the Canny edge detector~\cite{canny1986edge} to the masked image, using thresholds derived from local image intensities. This yields a binary edge map containing candidate ring boundaries.

Contours are then extracted from the edge map using the border-following algorithm by Suzuki et al.~\cite{Suzuki1985TopologicalSA}. The method traces the boundaries of connected components in a binary image and organizes the resulting contours into a hierarchical tree structure, capturing parent–child relationships between nested contours. This hierarchy is crucial for distinguishing the LAR’s outer and inner rings. Candidate contours are filtered to remove noise and irrelevant structures using the following criteria:
\begin{itemize}
    \item At least 5 points are required to fit an ellipse, so we require $N>5$ points.
    \item Minimum area $A$ must be at least $\geq 0.02\%$ of ROI to remove the spurious detections.
    \item Polygon vertices must be $\geq 6$ by Douglas-Peucker polygonal approximation\cite{doi:10.3138/FM57-6770-U75U-7727} to ensure that only sufficiently smooth, curved shapes are kept.
    \item \textbf{Circularity} (C) is computed:
    \begin{equation} C = \frac{4\pi A}{P^2}, \end{equation} where $P$ is the contour perimeter. 
\end{itemize}

Once all criteria are met, shape similarity is assessed using Hu moment invariants \cite{1057692}. The final score combines area and circularity with the Hu-based shape similarity:

\begin{equation}
CS = \frac{C * A}{\text{Shape Similarity}}
\end{equation}
The contour with highest score is selected as the \textbf{outer ring candidate.}

The inner ring is extracted using the hierarchical feature of the contour.  The algorithm processes all child contours of the selected outer ring and, for each candidate, checks:
\begin{itemize}
    \item \textbf{Scale ratio}, ensuring the inner ring area is between 20--80\% of the outer ring.
    
      \item \textbf{Center displacement:}
    \begin{equation*}
    d = \sqrt{(c_{x,\mathrm{cand}} - c_{x,\mathrm{ref}})^2 
    + (c_{y,\mathrm{cand}} - c_{y,\mathrm{ref}})^2} \le 10 \text{
    }
   \end{equation*}
    pixels, ensuring both ellipses are nearly concentric.
\end{itemize}

Among all valid inner candidates, the contour with the highest circularity score is selected as the \textbf{inner ring} contour.

\subsubsection{Ellipse Fitting and validation}
Ellipses are fitted to the selected inner and outer ring candidates using the direct least-squares method proposed by Fitzgibbon et al.\cite{fitzgibbon1999}. This approach fits a set of 2D contour points to the general conic equation:
\begin{equation}
Ax^2 + Bxy + Cy^2 + Dx + Ey + F = 0
\label{eq:ellipse}
\end{equation}
by minimising the sum of squared algebraic distances from the contour points to the conic:
\[
\sum (Ax_i^2 + Bx_i y_i + C y_i^2 + D x_i + E y_i + F)^2
\]
subject to the ellipse-specific constraint $B^2 - 4AC < 0$, which ensures the fitted conic is an ellipse rather than a hyperbola or parabola. The resulting conic coefficients are then converted into the 5D ellipse parameters: centre coordinates $(c_x, c_y)$, semi-axis lengths $(a, b)$, and rotation angle $(\theta)$.
These parameters serve as reference to quantify detection performance and towards pose estimation of the LAR. Key validation metrics are as follows:
\begin{itemize}
    \item \textbf{Axis-ratio similarity:}
    \begin{align*}
    \lvert (a/b)_{\mathrm{cand}} - (a/b)_{\mathrm{ref}} \rvert \le 0.1
    \end{align*}
    \item \textbf{Area-ratio for inner–outer pairs:}
    \vspace{-6pt}
    \begin{align*}
    k \in [0.2, 0.8], \quad
    \text{candidate } k \text{ within 5\% of reference } k
    \end{align*}
\end{itemize}

\begin{figure}[t]
  \centering
  \includegraphics[width=\columnwidth]{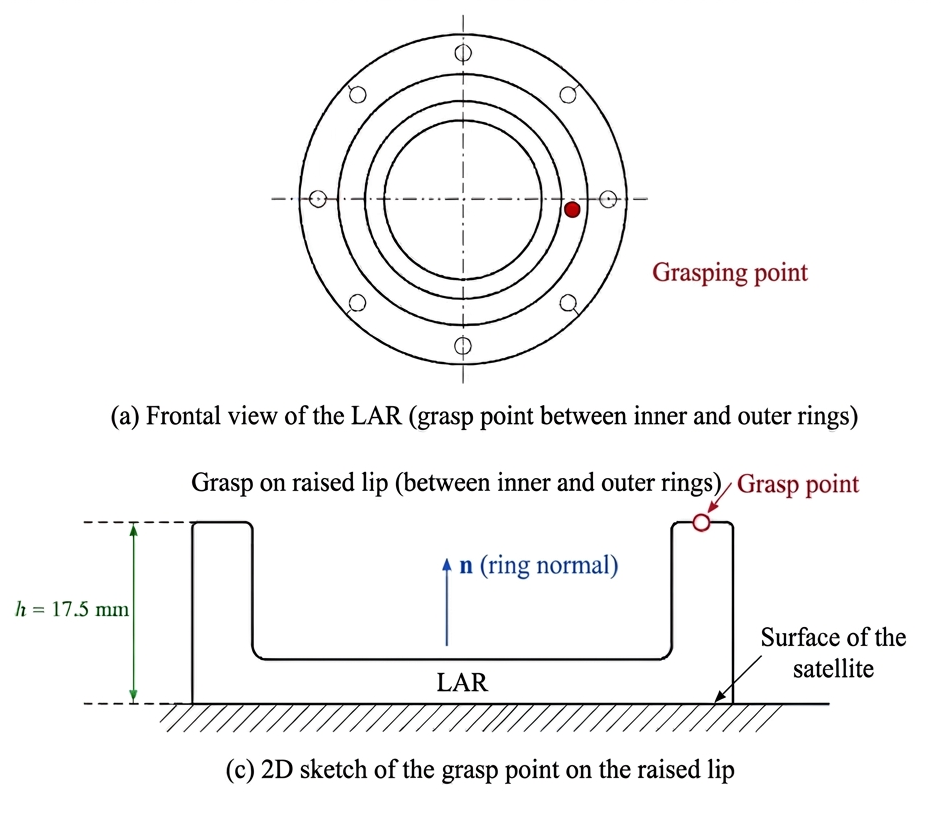}
  \caption{Launch Adapter Ring (LAR) geometry and grasp-point definition. (a) Frontal view of the LAR. (b) Cross-sectional schematic illustrating the grasp point on the raised lip between the inner and outer ring boundaries.}
  \label{fig:lar_geometry}
\end{figure}

\subsection{Grasp Estimation}
The fitted outer ellipse is converted into the LAR pose using the
closed-form conic method proposed by Safaee-Rad et al.\cite{safaeerad1992}. A
circle of known radius lying in 3D space projects to an ellipse in the image, and
this method inverts that projection to recover the orientation and position of the
ring plane from a single view. The image ellipse from \eqref{eq:ellipse} is first
expressed as the conic matrix:
\begin{equation}
\mathbf{C} =
\begin{bmatrix}
A & B/2 & D/2\\
B/2 & C & E/2\\
D/2 & E/2 & F
\end{bmatrix}.
\end{equation}
Using the calibrated camera intrinsics $\mathbf{K}$, the conic is back-projected
from the image plane into a cone of rays passing through the camera centre:
\begin{equation}
\mathbf{Q} = \mathbf{K}^{\top}\,\mathbf{C}\,\mathbf{K},
\end{equation}
where $\mathbf{Q}$ is the symmetric matrix of the viewing cone whose intersection
with the ring plane reproduces the observed ellipse. The eigen-decomposition of
$\mathbf{Q}$,
\begin{equation}
\mathbf{Q} = \mathbf{V}\,\mathrm{diag}(\lambda_1,\lambda_2,\lambda_3)\,\mathbf{V}^{\top},
\quad \lambda_1 \ge \lambda_2 > 0 > \lambda_3,
\end{equation}
yields the eigenvectors and eigenvalues from which the unit normal $\mathbf{n}$ of
the ring plane is recovered in closed form:
\begin{equation}
\mathbf{n} = \mathbf{V}
\left[\,
\sqrt{\tfrac{\lambda_1-\lambda_2}{\lambda_1-\lambda_3}},\;
0,\;
\pm\sqrt{\tfrac{\lambda_2-\lambda_3}{\lambda_1-\lambda_3}}
\,\right]^{\top}.
\label{eq:normal}
\end{equation}

The decomposition of a projected circle yields two candidate surface normals,
\(\mathbf{n}_1\) and \(\mathbf{n}_2\), corresponding to the mirror solutions of the monocular circular pose problem. Both candidates produce the same image ellipse under perspective projection and therefore cannot be distinguished from the ring geometry alone.

To resolve this ambiguity, an independent estimate of the spacecraft orientation is obtained from the satellite body. The spacecraft bus and solar-panel assemblies contain multiple families of parallel edges that define the dominant structural directions of the target. Under perspective projection, each family of parallel lines converges to a vanishing point in the image. Let \(\mathbf{v}_x\) and \(\mathbf{v}_y\) denote the homogeneous image coordinates of two orthogonal vanishing points corresponding to the principal directions of the spacecraft structure.

The associated 3-D directions in the camera frame are recovered by back-projecting the vanishing points through the intrinsic calibration matrix \(\mathbf{K}\),

\begin{equation}
\mathbf{d}_x=
\frac{\mathbf{K}^{-1}\mathbf{v}_x}
{\|\mathbf{K}^{-1}\mathbf{v}_x\|},
\qquad
\mathbf{d}_y=
\frac{\mathbf{K}^{-1}\mathbf{v}_y}
{\|\mathbf{K}^{-1}\mathbf{v}_y\|}.
\label{eq:vp_directions}
\end{equation}

Since the recovered vanishing directions correspond to orthogonal axes of the spacecraft body, they define a local spacecraft reference frame. The normal of the spacecraft mounting face is obtained as

\begin{equation}
\mathbf{n}_{vp}
=
\frac{\mathbf{d}_x \times \mathbf{d}_y}
{\|\mathbf{d}_x \times \mathbf{d}_y\|}.
\label{eq:vp_normal}
\end{equation}

In the considered target configuration, the Launch Adapter Ring (LAR) is mounted on a spacecraft face whose normal is aligned with vanishing direction as well. Consequently, the physically consistent ring normal is selected as the candidate that maximizes its alignment with the vanishing-point estimate,

\begin{equation}
\mathbf{n}^{*}
=
\arg\max_{\mathbf{n}\in\{\mathbf{n}_1,\mathbf{n}_2\}}
\left(
\mathbf{n}^{\top}\mathbf{n}_{vp}
\right).
\label{eq:normal_selection}
\end{equation}

Equivalently, the selected candidate minimizes the angular deviation

\begin{equation}
\theta=
\cos^{-1}
\left(
\mathbf{n}^{\top}\mathbf{n}_{vp}
\right).
\label{eq:normal_angle}
\end{equation}

The chosen normal \(\mathbf{n}^{*}\) defines the final orientation of the LAR in the camera frame, while the alternative mirror solution is discarded. By exploiting structural information from the spacecraft body, the ambiguity inherent to monocular circular pose estimation is removed, yielding a unique and physically consistent ring pose.
\subsubsection{Grasp Point Estimation}
The recovered ring pose $(\mathbf{o}, \mathbf{n})$, where $\mathbf{o}$ is the 3D
centre of the LAR and $\mathbf{n}$ its plane normal in the camera frame, is
converted into a 6-DoF grasp pose for a parallel-jaw gripper that closes across
the ring. Fig.~\ref{fig:lar_geometry} demonstrates the possible grasping point located on the LAR
lip. The grasp
point is taken on the ring area between the inner and outer ring: lifted along the ring normal by $h$ and placed at the
mean lip radius along a chosen radial direction $\mathbf{u}$ (any unit vector with
$\mathbf{u} \perp \mathbf{n}$):
\begin{equation}
\mathbf{p} = \mathbf{o} + h\,\mathbf{n}
           + \tfrac{1}{2}\,(r_{\mathrm{out}} + r_{\mathrm{in}})\,\mathbf{u},
\label{eq:grasp_point}
\end{equation}
with the two finger contacts at
$\mathbf{o} + h\mathbf{n} + r_{\mathrm{in}}\mathbf{u}$ and
$\mathbf{o} + h\mathbf{n} + r_{\mathrm{out}}\mathbf{u}$. The gripper frame is defined by its three axes, expressed in the camera frame.
The approach axis $\mathbf{z}_g$ points along the descent onto the ring (opposite
the ring normal), the closing axis $\mathbf{x}_g$ lies along the radial direction
in which the fingers close across the lip wall, and the remaining axis
$\mathbf{y}_g$ completes a right-handed frame:
\begin{equation}
\mathbf{z}_g = -\mathbf{n}, \qquad
\mathbf{x}_g = \mathbf{u}, \qquad
\mathbf{y}_g = \mathbf{z}_g \times \mathbf{x}_g .
\end{equation}
and gives the gripper rotation in the camera frame,
\begin{equation}
\mathbf{R}_g = \big[\, \mathbf{x}_g \;\; \mathbf{y}_g \;\; \mathbf{z}_g \,\big],
\end{equation}
which together with the grasp point $\mathbf{p}$ forms the homogeneous grasp
transform:
\begin{equation}
\mathbf{T}_g =
\begin{bmatrix}
\mathbf{R}_g & \mathbf{p}\\
\mathbf{0}^{\top} & 1
\end{bmatrix}.
\end{equation}

\section{Experiments and Results}

\subsection{Experimental Setup}
\begin{figure}[h]
    \centering
    \includegraphics[width=\linewidth]{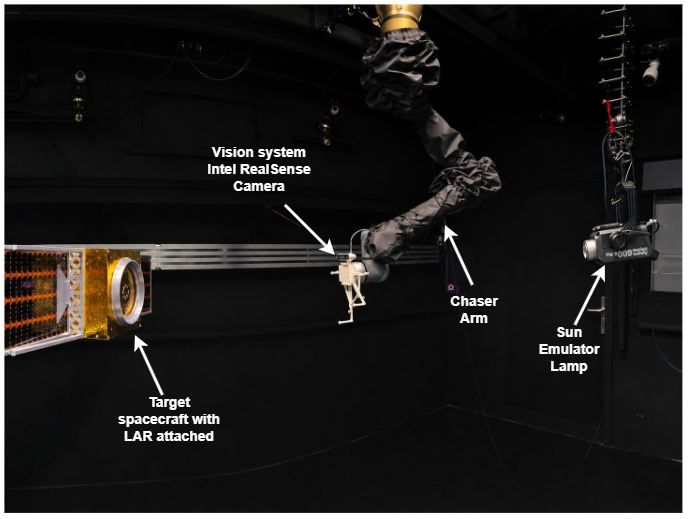}
    \caption{ Experimental Setup: UR10e arm eye-in-hand configuration, the satellite mockup
attached to the other UR10e arm, and a Godox LED light that mimics the sun.}
    \label{fig:exp setup}
\end{figure}

The experiments are conducted at the ZeroG Laboratory facility at the University of Luxembourg.  The experimental setup is demonstrated in Fig. \ref{fig:exp setup}. The setup consists
of an Intel RealSense D455 camera mounted on a UR10e robotic arm’s end-effector in
eye-in-hand configuration, which acts as a servicer spacecraft, and a satellite mockup
attached to another UR10e arm, which acts as the target satellite. The servicer follows a predefined 6-DoF trajectory. The mockup replicates the target satellite comprising a
$30\,\text{cm} \times 30\,\text{cm} \times 30\,\text{cm}$
MLI-covered cube, an attached Launch Adapter Ring
(250\,mm outer diameter, 180\,mm inner diameter), and two
deployable solar panels.

Illumination conditions were generated using the Godox SL-60 LED sun emulator positioned in front of the mockup, at a fixed camera exposure setting of 200. Intensity was varied from a minimum of 1.7\% up to a maximum of 39.4\% of the lamp's rated output. We define the 1.7–4\% range as normal illumination, representative of nominal, well-lit imaging without pronounced specular return, and the 18–39.4\% range as severe/challenging illumination. At the upper end of this range, direct specular reflection off the mockup's metallic and MLI surfaces produces localized sensor saturation along portions of the ring boundary, degrading edge contrast at precisely the pixels the fine-detection stage relies upon described in section \ref{fine det classical}; this is the dominant failure mode underlying the drop from F1 = 0.950 to F1 = 0.810 between the normal and overall conditions in Table II, and is illustrated in Fig. \ref{fig:successes}.

Two camera-motion regimes were tested. In the first, the camera-carrying arm was held static at two fixed stand-off distances (close range and far range, approximately 900 mm) while the mockup was reoriented through combinations of Euler-angle offsets (approximately 30° about Y, 10° about X, and 30–45° about Z) to vary the LAR's apparent viewing angle without introducing camera motion. In the second, the camera arm followed a continuous helical trajectory around the mockup while the mockup itself was held to a fixed rotational motion without translation, producing a continuously varying relative pose and viewing geometry representative of a servicer's approach trajectory. 

\subsection{Coarse Detection}
The coarse stage localizes the LAR as a bounding box. And properly getting a coarse detection of the ring is the foundation for fine detection. Hence, we evaluate it in two forms,
a classical geometry-driven detector and a learned YOLO26n detector, since the
choice trades robustness against computational cost~\cite{spaice2026}.

The learned detector trades computational cost for robustness~\cite{spaice2026}.
YOLOv26n network, fine-tuned from COCO-pretrained weights on our satellite dataset is compared against the classical pipeline on the same test
set Table~\ref{tab:datadriven}. YOLO26n reaches F1 score of 0.95 at a 98\% detection rate, against the
classical pipeline's 0.90 and 89\%. 

The learned detector is markedly more robust to uneven illumination and background
clutter, which is its main advantage for this application: it continues to return a
usable ROI under the lighting conditions where the classical detector fails due to hand-tuned thresholds, which leads to false detections. It is
not immune, however. Under extreme glare its bounding boxes tend to over-extend, as
specular highlights obscure the rim and the network overestimates the object's
spatial extent. The practical conclusion is that the learned ROI is the preferred
front end when the compute budget allows, because it keeps feeding the fine stage a
ring under precisely the conditions that silence the classical detector.

\begin{table}[h]
\centering
\caption{Comparison of coarse LAR detection methods.}
\label{tab:datadriven}
\renewcommand{\arraystretch}{1.2}
\setlength{\tabcolsep}{4pt}
\begin{tabular}{|l|c|c|c|c|c|}
\hline
\textbf{Method} &
\textbf{Precision} &
\textbf{Recall} &
\textbf{mAP$_{0.5:0.95}$} &
\textbf{Time (ms)} &
\textbf{Det. Rate} \\
\hline
Classical
& 0.91
& 0.90
& 0.81
& 3.9
& 89\% \\
\hline
YOLO26n
& \textbf{0.97}
& \textbf{0.93}
& \textbf{0.91}
& 8.3
& \textbf{98\%} \\
\hline
\end{tabular}
\end{table}

\subsection{Fine Detection}
In addition to the validation steps done in Section III - C, a few tests were carried out to analyze the detection accuracy. Ground truth annotations were used to compute quantitative performance metrics for each edge detection algorithm as well. The detected outputs were compared with the annotated reference data to measure detection accuracy, robustness, and consistency across the images.
\subsubsection{Evaluation Metrics}
A ring detection is considered \textit{successful} if the
pixel-level Intersection-over-Union (IoU) between the detected
ellipse region and the ground truth annotation satisfies
$\mathrm{IoU} \geq 0.5$, following the PASCAL VOC detection
standard~\cite{everingham2010}. Note that the pipeline's internal ring-pair
validation uses geometric criteria (centre displacement
$d \leq 10$\,px; area ratio $k \in [0.2, 0.8]$) as described
in Section III-C; the IoU criterion is used
solely for external evaluation and is independent of these
internal thresholds.
 
Based on this criterion, we report the following metrics:
\begin{itemize}
     \item \textbf{F1 score, Precision} and \textbf{Recall}
     \item \textbf{Mean IoU (mIoU):} the mean IoU computed over
          successful detections only, indicating localisation
          quality.
\end{itemize}
\subsubsection{Results}
\begin{figure}[b]
\centering

\begin{minipage}{0.31\columnwidth}
\centering
\includegraphics[width=\linewidth]{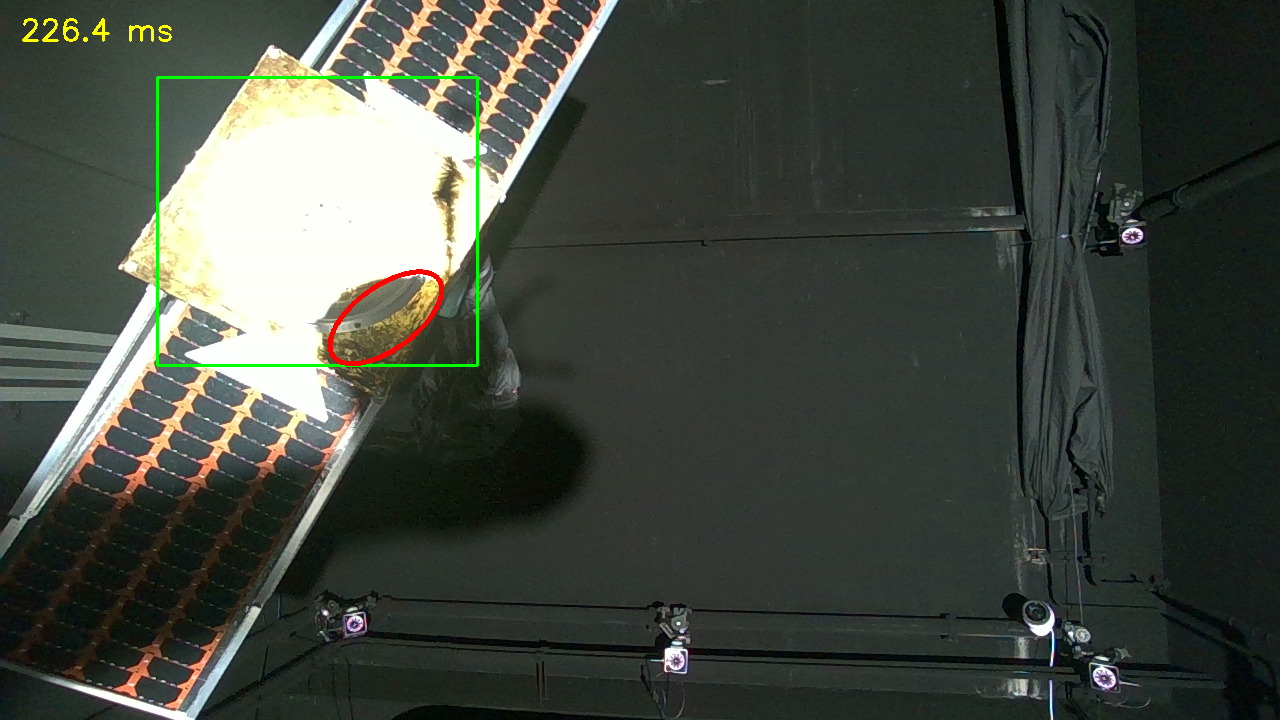}
\\(a)
\end{minipage}
\hfill
\begin{minipage}{0.31\columnwidth}
\centering
\includegraphics[width=\linewidth]{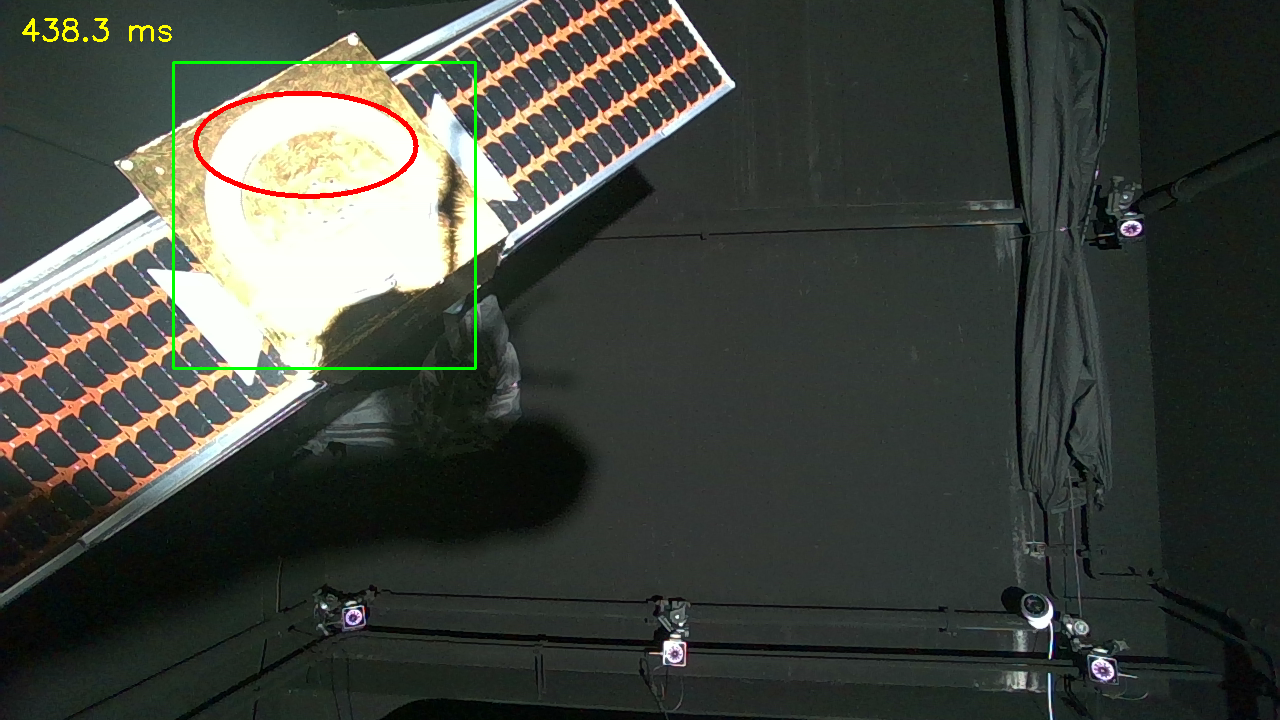}
\\(b)
\end{minipage}
\hfill
\begin{minipage}{0.31\columnwidth}
\centering
\includegraphics[width=\linewidth]{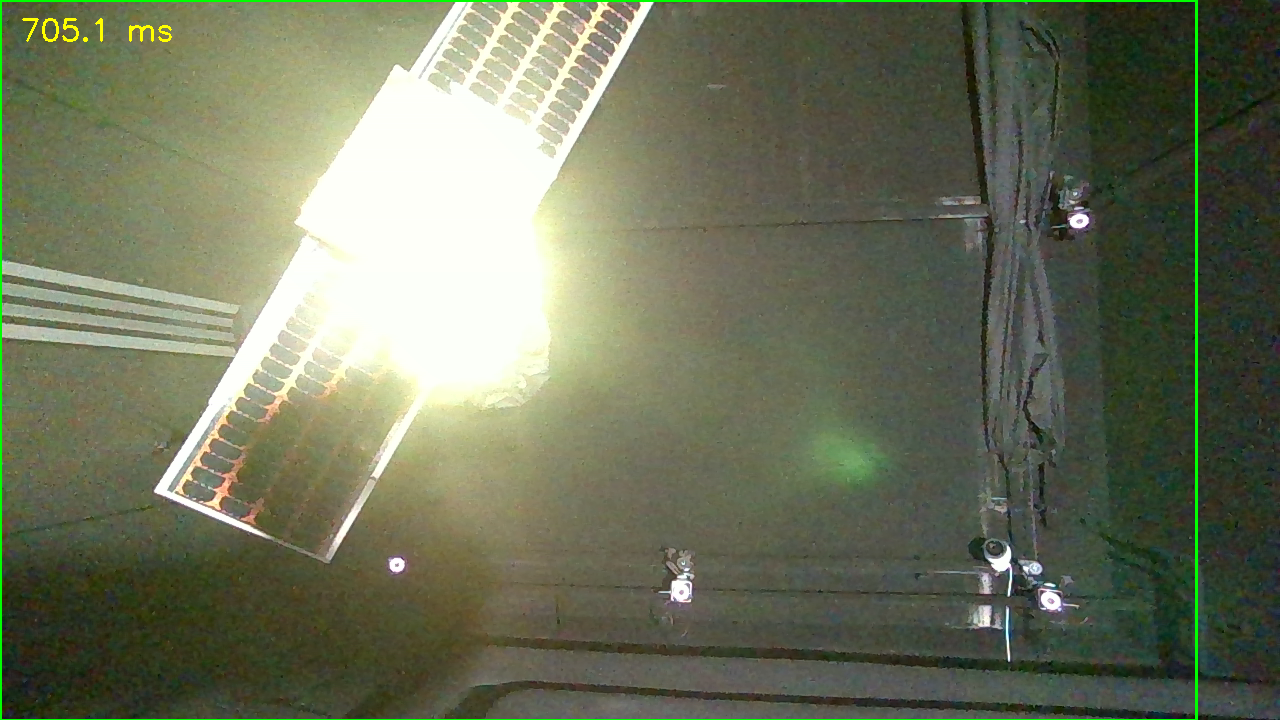}
\\(c)
\end{minipage}

\caption{Representative failure cases of the proposed ring detection framework under challenging illumination conditions.}
\label{fig:failure_cases}
\end{figure}

Table~\ref{tab:ring_normal_overall} presents the detection performance of the LAR detection on the dataset. Under normal illumination, it achieves an F1 score of 0.950 [95\,\%\, CI: 0.875--1.000] for outer ring. However, when the full dataset is considered, including images affected by severe illumination, specular reflections, and sensor saturation, the performance of the edge-detection stage degrades noticeably, even when an accurate coarse detection of the LAR is available. Outer ring detection accuracy F1 drops to 0.810. Despite the drop in detection rates, mIoU remains stable across conditions, indicating that when a ring is detected, the localisation quality is preserved.
Representative failure cases, where the
system produces false detections and fails to detect the LAR entirely, are shown in Fig. \ref{fig:failure_cases}.

\begin{figure}[h]
\centering

\begin{minipage}{0.48\columnwidth}
    \centering
    \includegraphics[width=\linewidth]{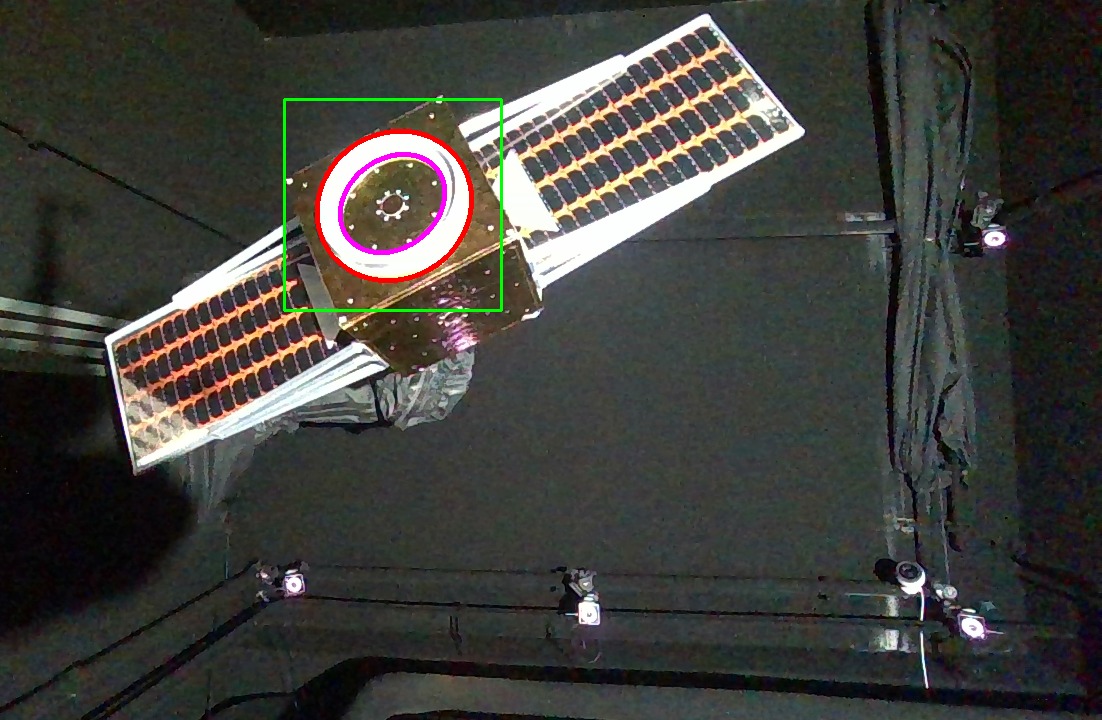}
    \\ 
\end{minipage}
\hfill
\begin{minipage}{0.48\columnwidth}
    \centering
    \includegraphics[width=\linewidth]{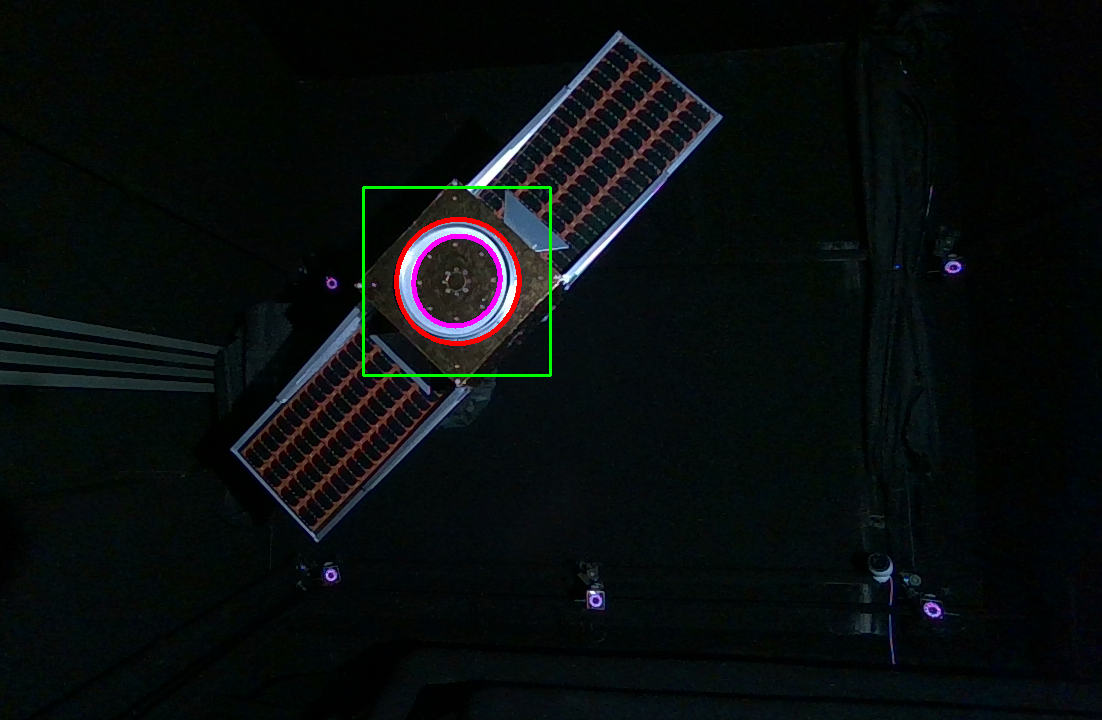}
    \\ 
\end{minipage}

\vspace{2mm}

\begin{minipage}{0.48\columnwidth}
    \centering
    \includegraphics[width=\linewidth]{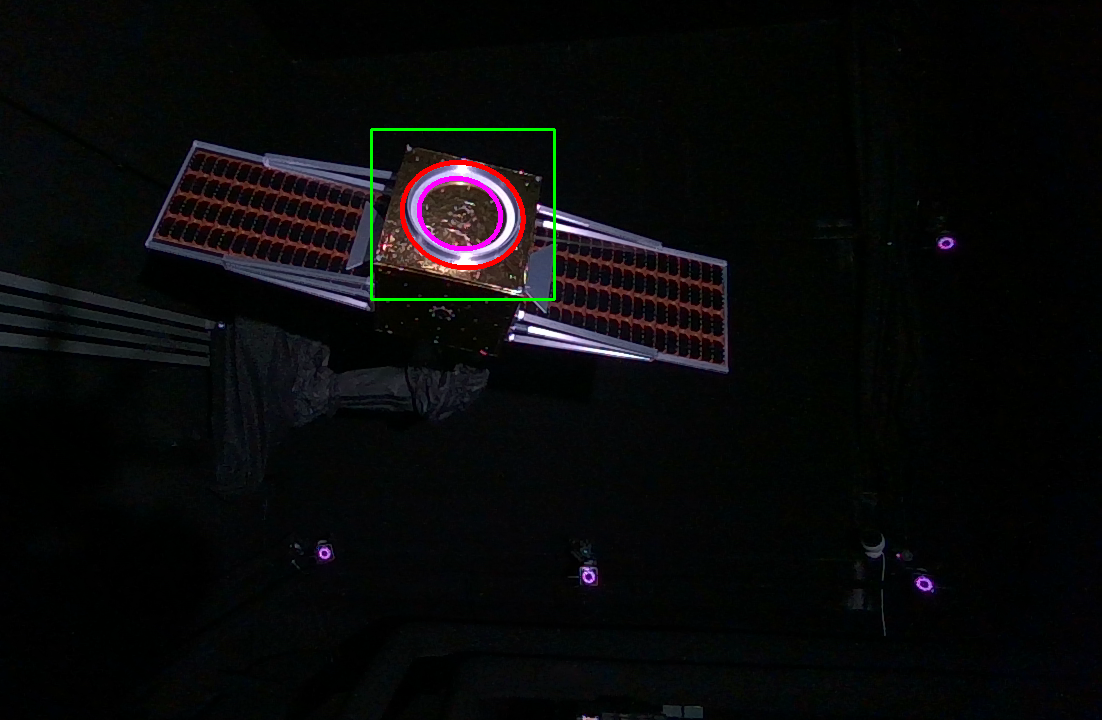}
    \\ 
\end{minipage}
\hfill
\begin{minipage}{0.48\columnwidth}
    \centering
    \includegraphics[width=\linewidth]{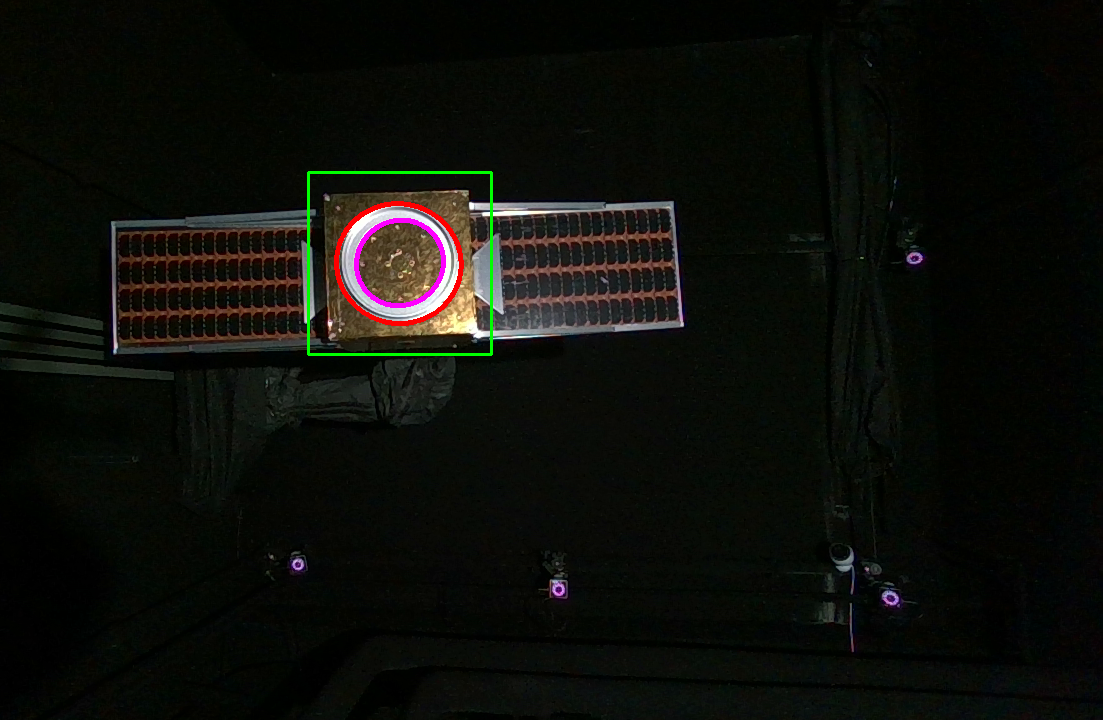}
    \\ 
\end{minipage}

\caption{Qualitative results of the proposed ring detection method under different illumination conditions.}
\label{fig:successes}
\end{figure}

The pipeline demonstrates consistent performance across
varying approach distances and viewing angles. Outer ring
F1 remains at 1.000 for both far-range images and close-range images.
\begin{table}[ht]
\centering
\small
\caption{Ring detection performance under normal illumination and across the full dataset.}
\label{tab:ring_normal_overall}
\renewcommand{\arraystretch}{1.2}

\begin{tabular}{|l|l|c|c|c|}
\hline
\textbf{
Condition} & \textbf{Ring} & \textbf{F1} & \textbf{95\% CI} & \textbf{mIoU} \\
\hline

\multirow{2}{*}{Normal}
& Outer & 0.950 & [0.875, 1.000] & 0.943 \\
\cline{2-5}
& Inner & 0.962 & [0.897, 1.000] & 0.931 \\
\hline

\multirow{2}{*}{Overall}
& Outer & 0.810 & [0.660, 0.874] & 0.941 \\
\cline{2-5}
& Inner & 0.768 & [0.650, 0.866] & 0.932 \\
\hline

\end{tabular}
\end{table}
Fig. \ref{fig:successes} shows the qualitative results of the detected rings from the proposed detection method.

\subsection{Grasp Estimation}

The pose estimation framework was evaluated against OptiTrack ground-truth measurements over a representative trajectory sequence consisting of 500 frames. A total of 488 frames (~98\%) satisfied the acceptance criterion and were included in the analysis, while 12 frames (~2\%) were rejected due to erroneous ellipse fits that produced unstable depth estimates.

\begin{figure}[!h]
\centering
\includegraphics[width=0.48\textwidth]{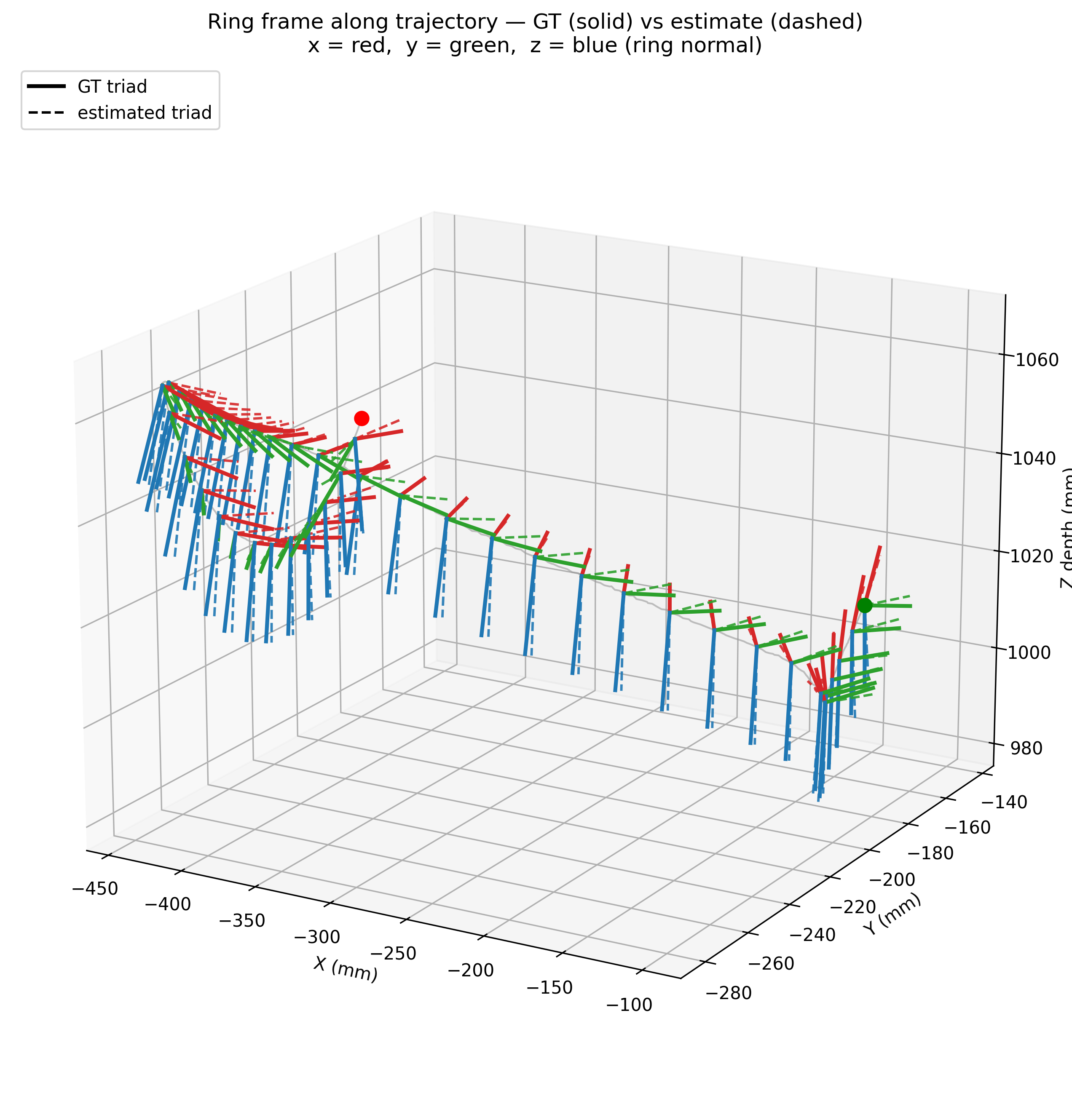}

{\small (a)}

\includegraphics[width=0.48\textwidth]{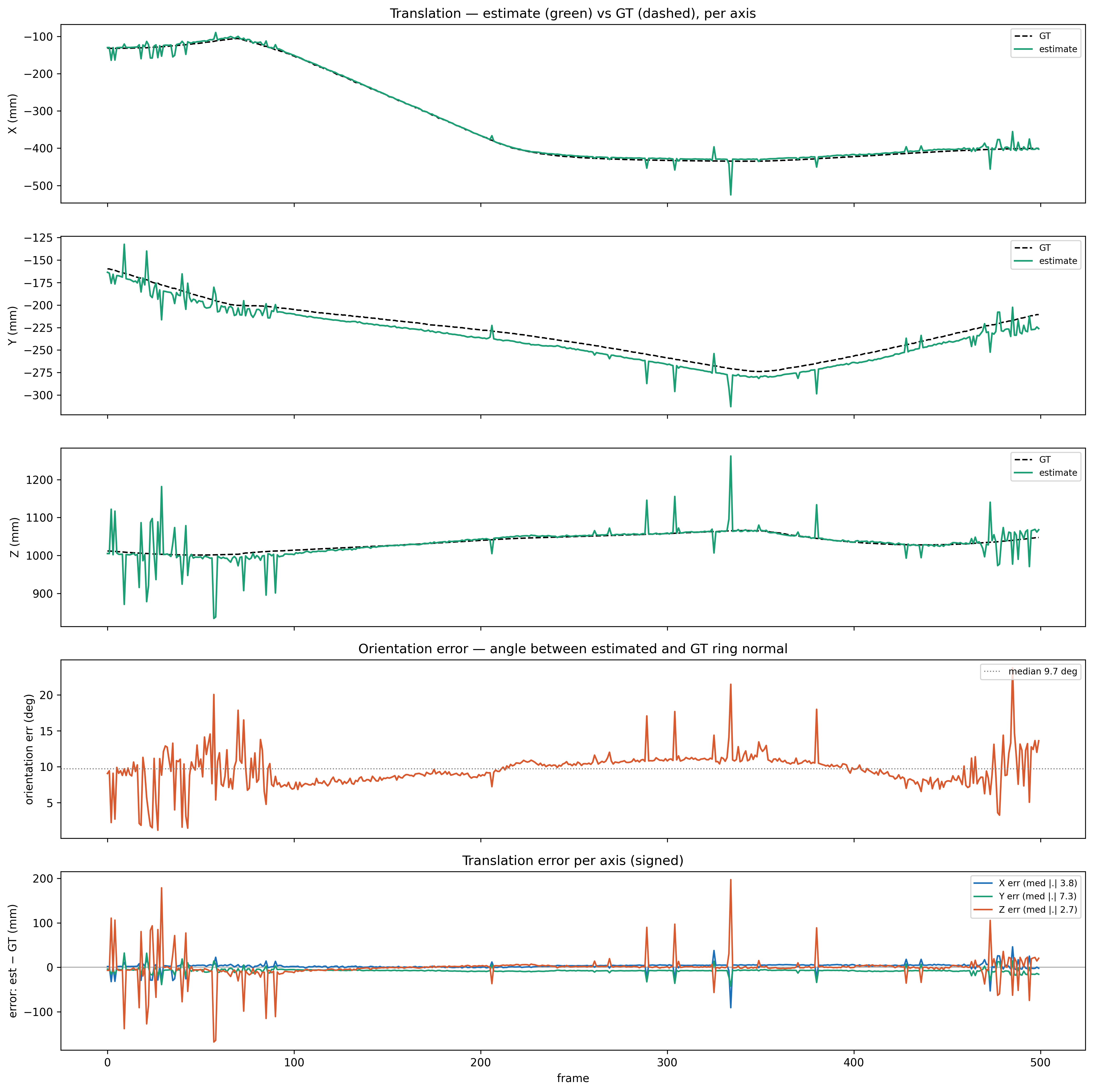}

{\small (b)}
\caption{Pose estimation performance of the proposed LAR pose estimation framework. (a) Comparison between the estimated LAR position and the OptiTrack ground truth over the evaluated trajectory. (b) Translation and orientation errors with respect to the OptiTrack ground truth.}
\label{fig:pose_results}
\end{figure}

Fig. \ref{fig:pose_results} presents the estimated and ground-truth ring frames along the trajectory together with the corresponding translational and rotational errors. Table~\ref{tab:pose} summarizes the resulting pose-estimation accuracy. Median absolute position errors of 3.8 mm, 7.3 mm, and 2.5 mm were obtained along the (X), (Y), and (Z) axes, respectively, corresponding to a median Euclidean position error of 9.0 mm. The median orientation error was ($9.7^\circ$), demonstrating accurate recovery of the ring pose throughout the rendezvous sequence.

Analysis of the error profiles indicates that the largest translational and rotational deviations are associated with frames affected by high illumination and specular reflections. Under these conditions, portions of the LAR boundary become partially saturated or exhibit reduced edge contrast, which degrades the accuracy of the ring-detection stage as indicated in the Fig. \ref{fig:failure_cases}. As the pose solver operates directly on the recovered ellipse geometry, inaccuracies in the detected ring contours propagate into the estimated pose. Consequently, the observed error peaks are primarily attributable to imperfect geometric observations rather than limitations of the underlying pose-estimation formulation.

\begin{figure}[t]
\centering
\includegraphics[width=0.49\columnwidth]{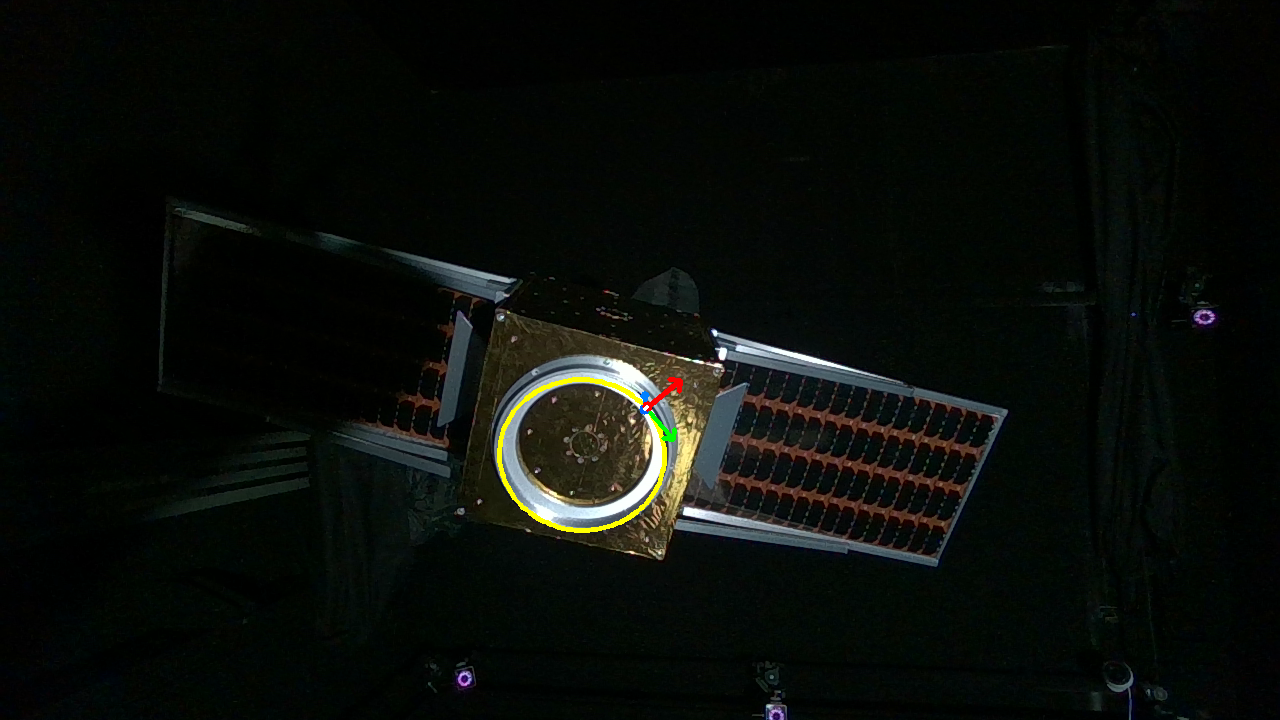}%
\hfill
\includegraphics[width=0.49\columnwidth]{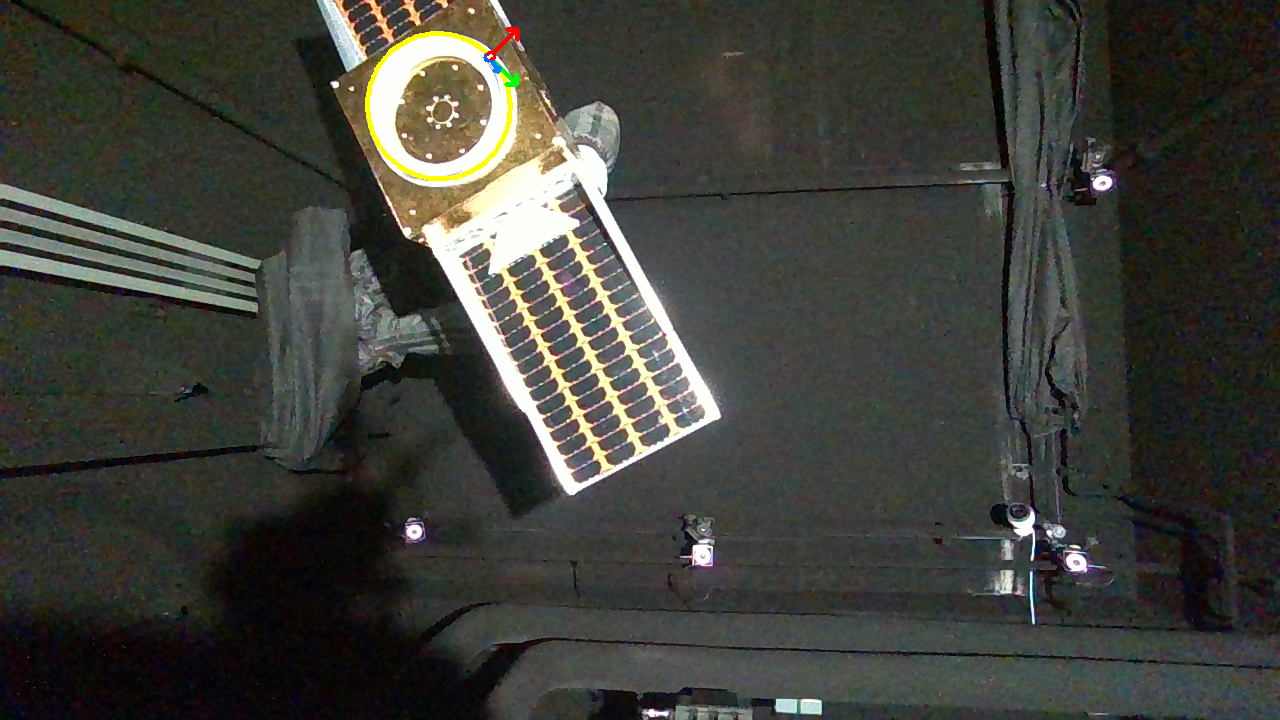}

\vspace{1.5mm}

\includegraphics[width=0.49\columnwidth]{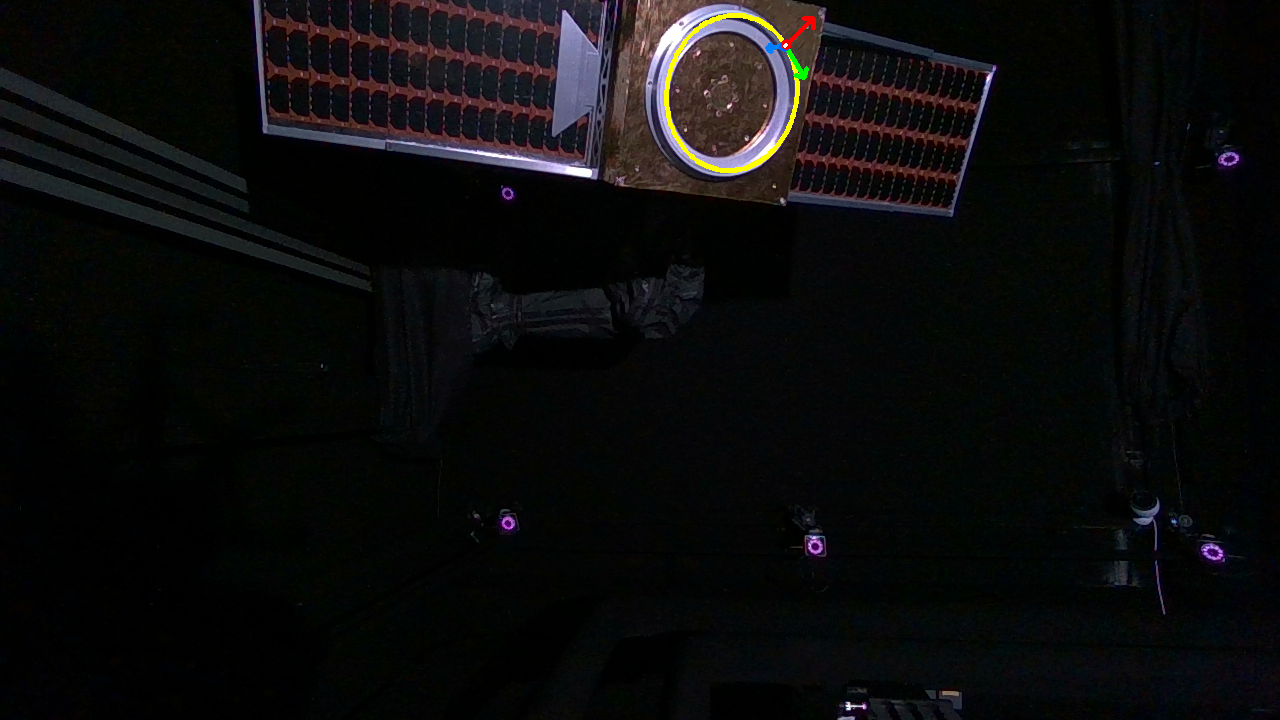}%
\hfill
\includegraphics[width=0.49\columnwidth]{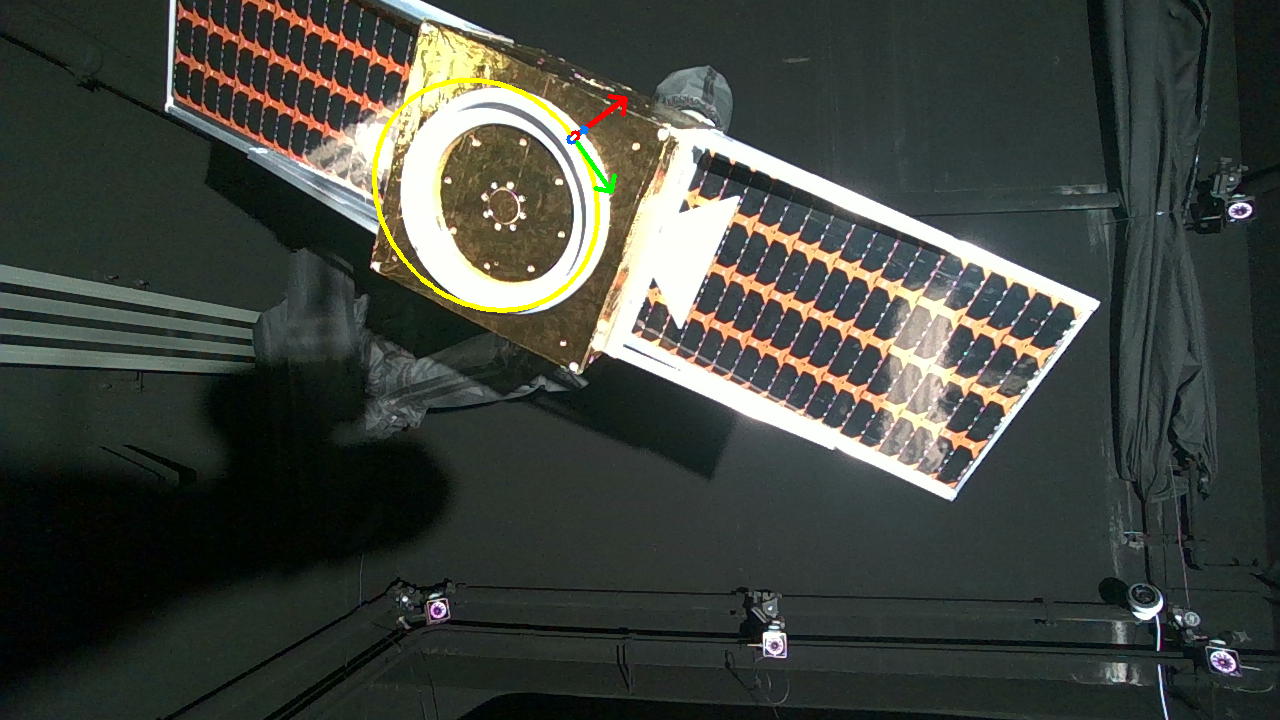}
\caption{Generation of the robotic grasp from the recovered Launch Adapter Ring (LAR) pose.}
\label{fig:grasp_generation}
\end{figure}

\begin{table}[t]
    \centering
    \caption{Pose estimation accuracy relative to the OptiTrack ground truth over the accepted frames (488/500, 98\%).}
    \label{tab:pose}
    \renewcommand{\arraystretch}{1.2}
    \begin{tabular}{|l|c|c|c|c|}
    \hline
    \textbf{Error Metric} & \textbf{$X$} & \textbf{$Y$} & \textbf{$Z$} & \textbf{Euclidean} \\
    \hline
    Median Absolute Error (mm) & 3.8 & 7.3 & 2.5 & 9.0 \\
    \hline
    Mean Signed Error (mm) & +2.9 & -7.3 & -0.7 & -- \\
    \hline
    Orientation Error (Median) & \multicolumn{4}{c|}{$9.7^\circ$} \\
    \hline
    Orientation Error (Mean) & \multicolumn{4}{c|}{$9.6^\circ$} \\
    \hline
\end{tabular}
\end{table}
For each recovered LAR pose, the corresponding grasp pose is generated, and the grasp point is reprojected into the image to verify the geometric consistency of the grasp. Since the grasp point is obtained by applying a fixed geometric offset ($\mathbf{p}=\mathbf{o}+h\mathbf{n}+r\mathbf{u}$) to the recovered LAR pose, its accuracy follows directly from the pose accuracy of Section III-D: a median translation error of 9.0\ mm at the ring centre carries through to the grasp point; the error
is primarily dominated by a systematic offset along the Y -
axis, while the remaining axes exhibit substantially smaller
deviations. An error of this magnitude is
tolerable for the task, because a parallel-jaw gripper does not require the contact
to be exact: its fingers open wider than the lip they close on, leaving clearance
that accommodates a small offset between the estimated and true grasp point, so the
fingers still straddle the lip and close on it. The lift $h=17.5\,\mathrm{mm}$ along the normal is  essential, omitting it places the grasp on the flange plane rather than on the lip, and the verification confirms the lifted point lands on the lip across the trajectory as shown in Fig. \ref{fig:grasp_generation}. The radial direction $\mathbf{u}$ is unconstrained by the symmetric ring, so it is chosen for reachability; any point on the rim is a valid grasp.

\section{Conclusions} 

This paper presented a complete vision-based framework for Launch Adapter Ring (LAR) detection, pose estimation, and grasp generation for on-orbit robotic capture. The proposed pipeline couples a lightweight deep-learning detector for coarse LAR localization with a geometry-based fine detection stage that exploits the ring's circular structure through edge extraction and ellipse fitting. The recovered ring geometry is then used to estimate the six-degree-of-freedom pose of the LAR and to generate a grasp pose on its raised lip suitable for parallel-jaw robotic grasping.

Experimental evaluation showed that both the inner and outer ring boundaries were detected accurately, and that pose recovery was reliable under nominal imaging conditions. The geometric pose estimation stage proved stable whenever it was supplied with accurate ring observations, confirming the LAR as a viable grasping feature for vision-based on-orbit servicing. Failure-case analysis traced the largest pose deviations to severe illumination variation, specular reflection, and image saturation, all of which degrade edge extraction and, in turn, the quality of ellipse fitting and pose recovery.

Future work follows directly from this characterization and limitations of the current pipeline. The first concerns the fine detection stage's reliance on image gradients, which is the underlying cause of its sensitivity to illumination. Rather than incrementally refining the existing edge-detection stage, future work will pursue an illumination-robust, learning-based boundary model capable of segmenting LAR contours directly under adverse imaging conditions, replacing gradient-dependent edge detection entirely. The second concerns the disambiguation of the ring's surface normal from its elliptical projection: the current pipeline resolves this mirror ambiguity independently at each frame using vanishing-point geometry, with no mechanism to enforce consistency across a sequence. In the present work, occasional per-frame disambiguation errors are left to be absorbed by the closed-loop nature of the visual servoing scheme, which continuously re-estimates pose as new frames arrive. Future work will nonetheless investigate temporal disambiguation strategies that exploit the smoothness of the servicer's approach trajectory, with the aim of resolving such ambiguities before they can propagate to the control loop.

\bibliography{reference}
\bibliographystyle{IEEEtran}

\end{document}